\documentclass[conference]{IEEEtran}
\IEEEoverridecommandlockouts
\usepackage{graphicx}
\usepackage{cite}
\usepackage{picinpar}
\usepackage{amsmath}
\usepackage{url}
\usepackage{flushend}
\usepackage[latin1]{inputenc}
\usepackage{colortbl}
\usepackage{soul}
\usepackage{multirow}
\usepackage{pifont}
\usepackage{color}
\usepackage{alltt}
\usepackage[hidelinks]{hyperref}
\usepackage{enumerate}
\usepackage{siunitx}
\usepackage{epstopdf}
\usepackage{pbox}
\usepackage{amsfonts}
\usepackage{bm}
\usepackage{empheq}
\usepackage[caption=false, font=footnotesize]{subfig}
\usepackage{algorithm2e}
\usepackage{amsthm}

\def\BibTeX{{\rm B\kern-.05em{\sc i\kern-.025em b}\kern-.08em
    T\kern-.1667em\lower.7ex\hbox{E}\kern-.125emX}}
\title{Force Sensorless Learning-Based Adaptive Admittance Control for Cooperative Dual-Arm Manipulations

\thanks{This work was supported by the Natural Sciences and Engineering Research Council (NSERC), Canada, and UTFORSK Grant (UTF-2024/10370), Norwegian Directorate for Higher Education and Skills (HK-dir), Norway.}
}
\author{
\IEEEauthorblockN{Nuo~Chen, Ya-Jun~Pan}
\IEEEauthorblockA{
\textit{Dept. of Mechanical Engineering}\\
\textit{Dalhousie University}\\
Halifax, Canada\\
nuo.chen@dal.ca, yajun.pan@dal.ca
}
\and
\IEEEauthorblockN{Jayant~Singh}
\IEEEauthorblockA{
\textit{Mechatronics Innovation Lab (MIL)}\\
Grimstad, Norway\\
jayant@mil-as.no
}
\and
\IEEEauthorblockN{Jing~Zhou}
\IEEEauthorblockA{
\textit{Dept. of Engineering Sciences}\\
\textit{University of Agder}\\
Grimstad, Norway\\
jing.zhou@uia.no
}
}
\begin{document}
\maketitle
\thispagestyle{empty}
\pagestyle{empty}

\begin{abstract}
Physical human-robot interaction (pHRI) in dual-arm manipulation requires reliable force feedback and adaptive compliance. However, force and torque sensors increase hardware costs and usually are quite noisy in measurements, while fixed admittance parameters may not adapt to varying payloads and interaction forces. This paper proposes a learning-based adaptive admittance framework without force/torque measurements for cooperative manipulation tasks. A three-layer neural network (NN) trained with real robot data compensates for residual errors in a momentum-based force observer. The estimated forces are used by a Cartesian admittance controller, whose stiffness is adjusted online through a proximal policy optimization (PPO) policy in reinforcement learning (RL). The policy is trained in a randomized MuJoCo dual-arm cooperative transportation environment and then transferred to two physical UFactory xArm7 manipulators. Simulation and real-time experiments demonstrate the feasibility of integrating sensorless force estimation with learning-based compliance adaptation for cooperative manipulation.

\end{abstract}
\begin{IEEEkeywords}
dual-arm manipulation, force estimation, neural network, admittance control, reinforcement learning
\end{IEEEkeywords}
\section{Introduction}
Collaborative robots (COBOTs) are increasingly used in tasks that involve physical contact with humans and the environment. Cooperative manipulation involving multiple manipulators is particularly useful for object handling. In this setting, the object and robots are dynamically coupled and the generalized force is the summation of the individual end-effector (EE) forces. To regulate forces in such closed-chain systems, impedance control \cite{Szewczyk_2002_JRS} has become a common strategy compared to pure position control, which may lead to excessive internal forces. An alternative formulation is to model the cooperative system as a single virtual manipulator defined by the relative motion between the EEs \cite{Lee_2013_TIE}. The controller must ensure accurate motion while allowing the robots to respond compliantly to external forces. This requires reliable force feedback and appropriate compliance control.

\begin{figure*}[t]
    \centering
    \includegraphics[width=1\linewidth]{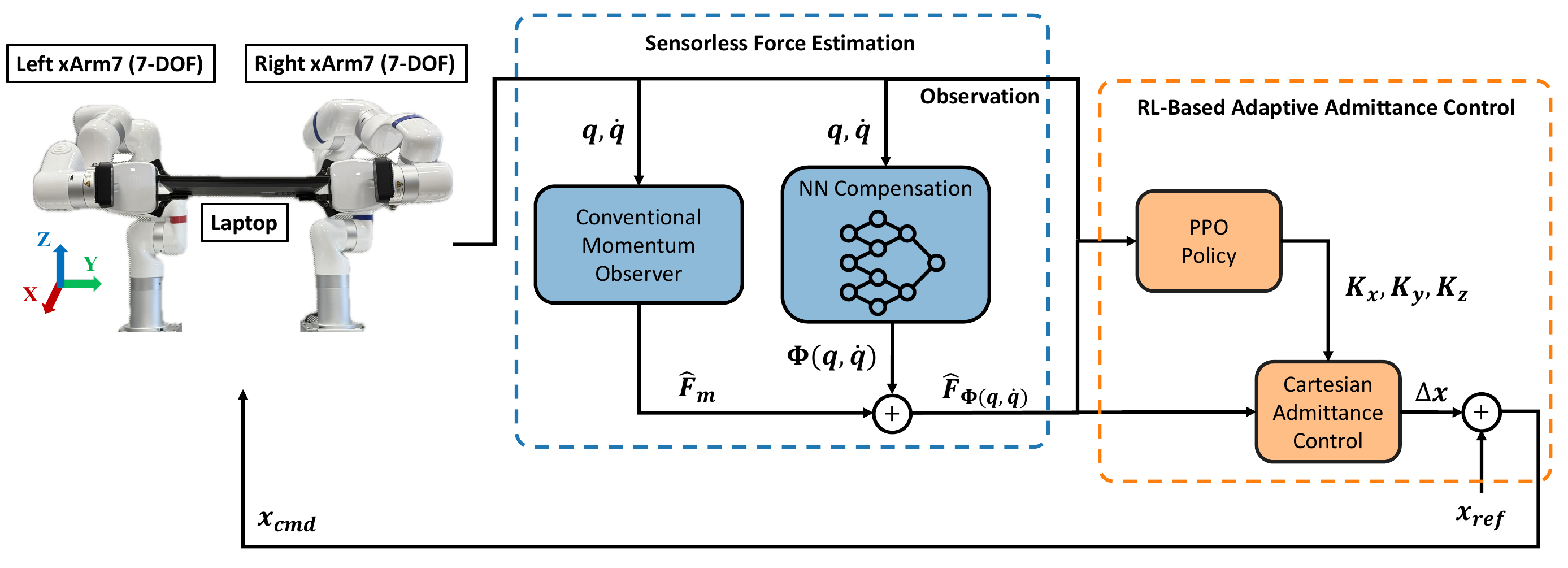}
    \caption{Overview of the proposed sensorless adaptive admittance framework for dual-arm manipulation. Each arm uses a momentum observer with NN compensation to estimate interaction forces. A PPO policy adjusts the Cartesian translational stiffness, while the admittance controller generates compliant position offsets.}
    \label{fig:Diagram}
\end{figure*}

Interaction forces are usually measured by force and torque sensors~\cite{Huo_2025_Actuators,Al_2021_RCIM}, which may add hardware cost and require additional integration. Their signals may also contain noise. Sensorless methods offer another approach by estimating external forces from robot states and dynamic models~\cite{Cao_2021_RCIM}. Momentum-based observers are widely used for this purpose because they do not require joint angular acceleration measurements~\cite{Park_2022_TMECH,Haddadin_2017_TRO}. However, the accuracy depends on the prior knowledge of the robot model. Friction, unmodeled dynamics, and control errors can introduce noticeable estimation errors~\cite{Kommuri_2022_TMech}. Obtaining reliable force estimates without sensors remains challenging when the robot operates under various interaction conditions.

One way to improve model-based estimation and control is to incorporate neural networks (NNs). Instead of relying entirely on an accurate dynamic model, NNs can learn uncertain or unmodeled terms from data. These methods have been used for friction compensation~\cite{Liu_2021_RCIM}, unknown payload adaptation~\cite{Chen_2025_IECON}, and trajectory tracking under uncertain conditions~\cite{Yu_2024_TIE,Cao_2023_TNNLS}. Despite these developments, the performance of learning-based methods still depends on the training data and their ability to handle unseen conditions~\cite{Chen_2024_TIE}. In addition, accurate tracking and force estimation do not determine how a robot should respond to physical contact. This also depends on the compliance design in the controller.

Admittance control provides a practical way to design the robot's compliance. However, fixed parameters often struggle with balancing the tracking accuracy and compliant interaction. High stiffness has a better tracking performance but limits compliance and may cause chattering. Low stiffness allows softer motion under external forces at the cost of tracking accuracy. To address this trade-off and avoid manual selection, variable admittance and impedance control adjust controller parameters according to task conditions. Recent studies have demonstrated reinforcement learning (RL) for online impedance adaptation~\cite{Anand_2024_ACCESS,Zhang_2024_RAL} and learning-based variable impedance control with stability considerations~\cite{Jin_2025_TMECH}. These approaches have been developed for variable admittance control as well, including RL-based adaptation for robotic assembly~\cite{Su_2026_RCIM}, passivity-constrained parameter control~\cite{Nini_2025_IROS}, and model predictive admittance control~\cite{Mahfouz_2026_ICRA}. For dual-arm manipulation, an RL-based variable impedance framework was proposed for coordinated object handling~\cite{Karim_2025_ICRA}. Recent findings also suggest that controller gains can significantly influence policy learning and sim-to-real transfer~\cite{Bronars_2026_RSS}. However, integrating learning-based compliance control with reliable sensorless force feedback remains challenging, particularly in physical dual-arm systems.

Several issues remain when these methods are applied to physical dual-arm systems. Many variable admittance approaches use measured interaction forces, while sensorless observers are usually studied as separate estimation modules. Furthermore, several learning-based tuning methods are evaluated only in simulation studies. DA-VIL~\cite{Karim_2025_ICRA}, for example, was evaluated in MuJoCo, leaving its performance on physical dual-arm hardware unverified. These observations motivate the study of sensorless compliance adaptation on real dual-arm platforms. To investigate this problem, this paper presents a sensorless learning-based adaptive admittance framework for the cooperative dual-arm manipulation as shown in Fig.~\ref{fig:Diagram}. A momentum observer estimates external forces, and an NN compensates for its residual estimation errors. A proximal policy optimization (PPO) policy then adjusts the Cartesian translational stiffness according to the interaction conditions. The resulting stiffness is used by an admittance controller to generate compliant motion. The policy is trained in a randomized MuJoCo environment and subsequently deployed on two physical 7-degree-of-freedom (DoF) UFactory xArm7 manipulators.

The main contributions of this paper are summarized as follows:
\begin{enumerate}
    \item A sensorless force estimation method is implemented on xArm7 manipulators. It combines a momentum observer with NN residual compensation and operates without dedicated force or torque sensors during the online execution.

    \item A learning-based variable admittance policy is developed. PPO outputs the Cartesian translational stiffness of a mass-spring-damper system to generate a compliant offset.

    \item The integrated framework is evaluated through dual-arm trajectory tracking and physical interaction experiments. The experimental results show the effectiveness of the sensorless force estimation and adaptive compliance under external disturbances implemented on the two UFactory xArm7 manipulators.
\end{enumerate}

\section{System Overview}
\begin{figure}[t]
    \centering
    \subfloat[Physical dual-arm setup.]{
        \includegraphics[width=0.55\linewidth]{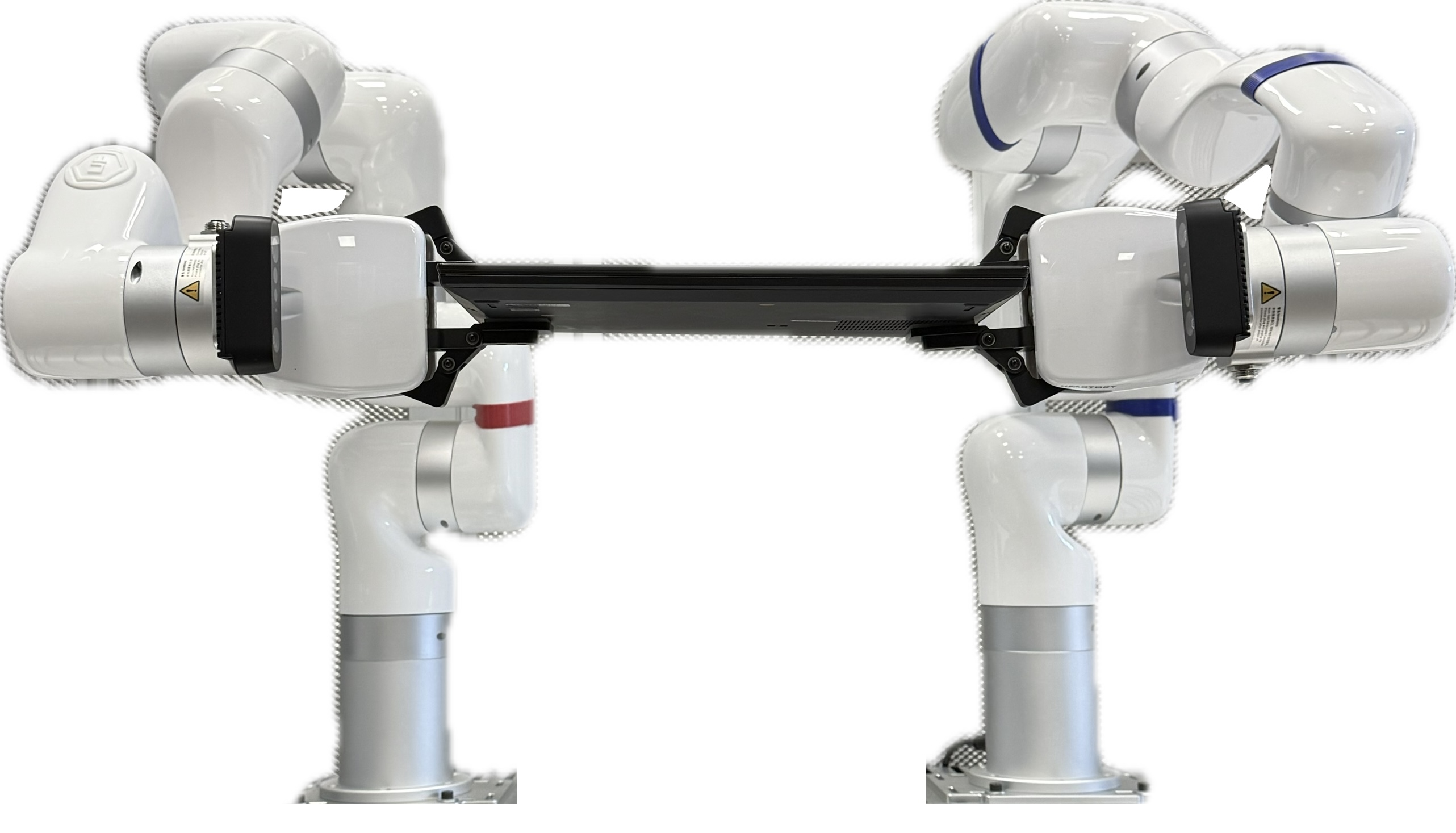}}
    \subfloat[MuJoCo dual-arm setup.]{
        \includegraphics[width=0.45\linewidth]{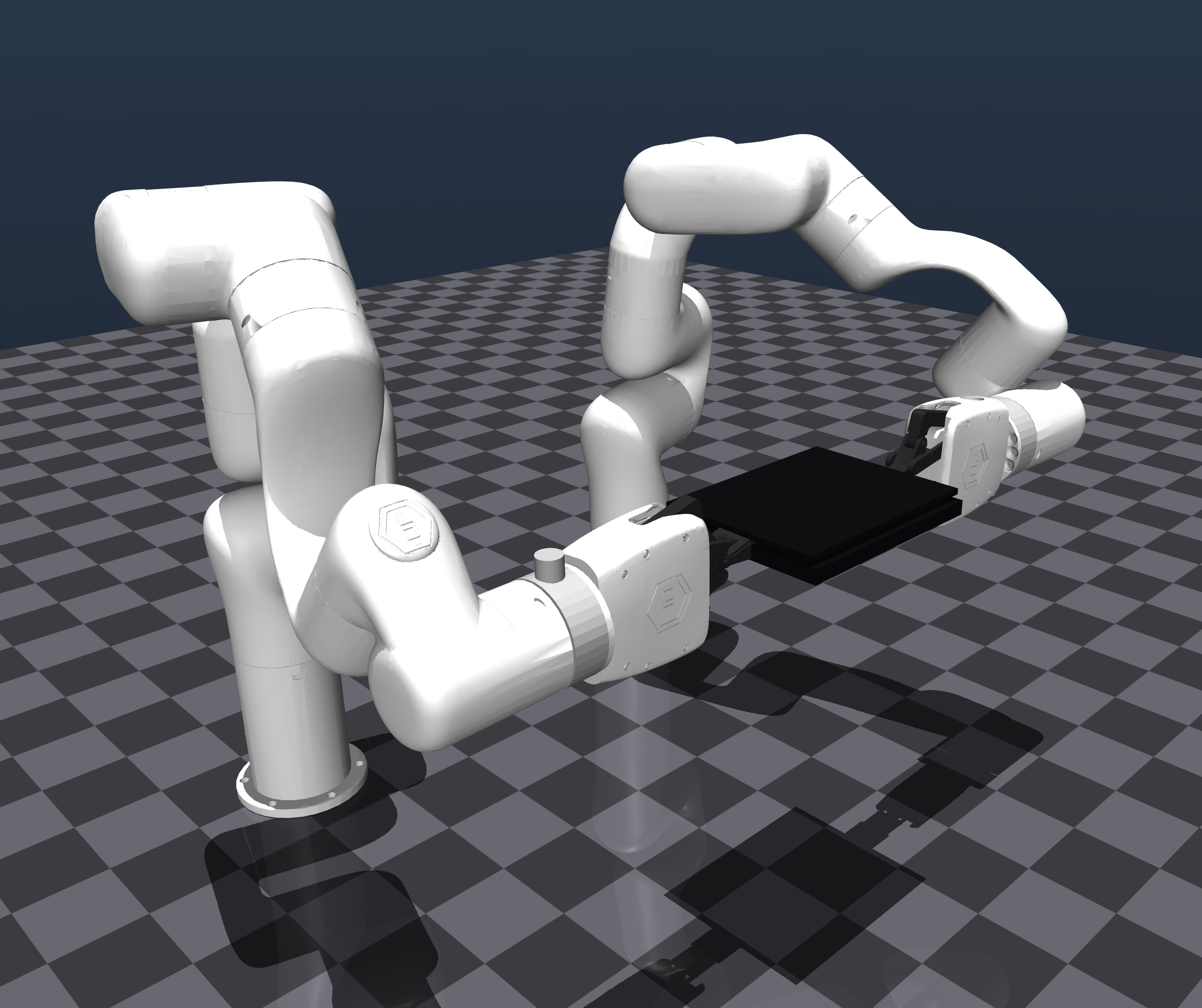}}
    \caption{Cooperative transportation platforms used for (a) experimental studies and (b) MuJoCo environment for policy training.}
    \label{fig:Robot}
\end{figure}

The proposed framework considers a dual-arm system with two 7-DOF manipulators as shown in Fig. \ref{fig:Robot}. For each manipulator, the joint-space dynamics can be written as
\begin{equation}
    \mathcal{M}(\bm{q})\bm{\ddot{q}}
    +\mathcal{C}(\bm{q},\bm{\dot{q}})\bm{\dot{q}}
    +\mathcal{G}(\bm{q})
    =\bm{\tau}_{\mathrm{cmd}}+\bm{\tau}_d,
    \label{dynamic_js}
\end{equation}
where $\bm{q}$, $\bm{\dot{q}}$, and $\bm{\ddot{q}}\in\mathbb{R}^{7}$ denote the joint position, velocity, and acceleration, respectively. The matrices $\mathcal{M}(\bm{q})\in\mathbb{R}^{7\times 7}$ and $\mathcal{C}(\bm{q},\bm{\dot{q}})\in\mathbb{R}^{7\times 7}$ represent the inertia and Coriolis terms, while $\mathcal{G}(\bm{q})\in\mathbb{R}^{7}$ is the gravity vector. The term $\bm{\tau}_{\mathrm{cmd}}\in\mathbb{R}^{7}$ denotes the torque generated by the low-level controller. The lumped disturbance is defined as
$\bm{\tau}_d=\bm{\tau}_f+\bm{\tau}_u+\bm{\tau}_e$,
where $\bm{\tau}_f$, $\bm{\tau}_u$, and $\bm{\tau}_e$ represent joint friction, unmodeled dynamics, and external torques, respectively.

For cooperative manipulations, a shared translational offset $\Delta\bm{x}\in\mathbb{R}^{3}$ is added to two arms' desired positions:
\begin{equation}
    \bm{x}_{i,\mathrm{cmd}}
    =\bm{x}_{i,\mathrm{ref}}+\Delta\bm{x},
    \qquad i\in\{L,R\},
    \label{eq:ref}
\end{equation}
where $\bm{x}_{i,\mathrm{ref}}$ and $\bm{x}_{i,\mathrm{cmd}}$ are the original and modified Cartesian position trajectories of Arm $i$, respectively. Applying the same offset allows both arms to respond to external forces while preserving the same relative displacement between them. The compliant offset is generated by a virtual mass-spring-damper system:
\begin{equation}
    \bm{M}\Delta\ddot{\bm{x}}
    +\bm{D}(t)\Delta\dot{\bm{x}}
    +\bm{K}(t)\Delta\bm{x}
    =\hat{\bm{F}},
    \label{eq:adm}
\end{equation}
where $\bm{M}\in\mathbb{R}^{3\times3}$ is the constant, positive-definite inertia matrix. The matrices $\bm{D}(t)$ and $\bm{K}(t)$ are the time-varying damping and stiffness matrices, respectively. All three matrices are diagonal, allowing the translational axes to be controlled independently within the admittance model. The force term $\hat{\bm{F}}\in\mathbb{R}^{3}$ denotes the interaction force estimation, which is the summation of the estimated interaction forces from both arms.

\textit{Property 1}: The inertia matrix $\mathcal{M}(\bm{q})$ is symmetric positive definite, and the matrix $\dot{\mathcal{M}}(\bm{q}) - 2\mathcal{C}(\bm{q}, \bm{\dot{q}})$ is skew-symmetric and it satisfies that $\dot{\mathcal{M}}(\bm{q}) = \mathcal{C}(\bm{q}, \bm{\dot{q}}) + \mathcal{C}^{T}(\bm{q}, \bm{\dot{q}})$.

\section{Methodology}

\subsection{Proposed Momentum Observer Design}
The generalized momentum observer was originally proposed to eliminate the need for joint angular acceleration estimates, which are usually noisy in robotic systems. Moreover, the momentum observer avoids the inversion of the robot inertia matrix $\mathcal{M}(\bm{q})$.

The generalized momentum $\bm{p} \in \mathbb{R}^{7}$ of the manipulator is defined as
\begin{equation}
    \bm{p} = \mathcal{M}(\bm{q})\dot{\bm{q}}.
    \label{eq:momentum}
\end{equation}

The derivative of the momentum in \eqref{eq:momentum} is derived as
\begin{equation}
    \dot{\bm{p}}
    =
    \mathcal{M}(\bm{q})\ddot{\bm{q}}
    +
    \dot{\mathcal{M}}(\bm{q})\dot{\bm{q}}.
    \label{eq:momentum_dot}
\end{equation}

Combining the joint-space dynamics in \eqref{dynamic_js} with
\eqref{eq:momentum_dot} and applying \textit{Property~1}, the momentum dynamics can be rewritten as
\begin{equation}
    \dot{\bm{p}}
    =
    \bm{\tau}_\mathrm{cmd}
    +
    \mathcal{C}^{T}(\bm{q},\dot{\bm{q}})\dot{\bm{q}}
    -
    \mathcal{G}(\bm{q})
    +
    \bm{\tau}_d.
    \label{eq:momentum_simplified}
\end{equation}

A residual signal $\bm{r} \in \mathbb{R}^{7}$ is introduced to act as an estimated disturbance torque $\hat{\bm{\tau}}_d$ for the disturbance torque $\bm{\tau}_d$, defined as
\begin{equation}
    \hat{\bm{\tau}}_d
    =
    \bm{r}
    =
    K_{O}
    \left(
    \bm{p}-\hat{\bm{p}}
    \right),
    \label{eq:residual}
\end{equation}
where $K_{O} = \text{diag}\{k_{O,i}\} > 0 \in \mathbb{R}^{7 \times 7}$ is the diagonal gain matrix for the observer. In this paper, $k_{O,i}=15$. According to the momentum dynamics \eqref{eq:momentum_simplified} and the residual definition \eqref{eq:residual}, the observer update law is defined as
\begin{align}
    \dot{\hat{\bm{p}}} &= \bm{\tau}_\mathrm{cmd} + \mathcal{C}^{T}(\bm{q},\dot{\bm{q}})\dot{\bm{q}} - \mathcal{G}(\bm{q}) + \bm{r},\\
    \dot{\bm{r}} &= K_{O} (\dot{\bm{p}}-\dot{\hat{\bm{p}}}).
    \label{eq:update_law}
\end{align}

The momentum observer output $\bm{r}(t) \in \mathbb{R}^{7}$ is expressed as
\begin{align}
    \bm{r}
    = K_{O} \Bigl[
    &\bm{p}(t) - \bm{p}(0)\notag\\
    &
    - \int_0^t
    \left(
    \bm{\tau}_\mathrm{cmd}
    + \mathcal{C}^{T}(\bm{q},\dot{\bm{q}})\dot{\bm{q}}
    - \mathcal{G}(\bm{q})
    + \bm{r}
    \right)
    \, ds
    \Bigr].
    \label{eq:observer_output}
\end{align}

The lumped disturbance $\hat{\bm{W}}_m \in \mathbb{R}^{6}$ at the EE can then be estimated as
\begin{equation}
    \hat{\bm{W}}_m = \left(J^{T}(\bm{q})\right)^{\dagger}\bm{r},
    \label{eq:F_ext_hat}
\end{equation}
where $(\cdot)^{\dagger}$ denotes the Moore--Penrose pseudoinverse, $\hat{\bm{W}}_{m}=\begin{bmatrix}\hat{\bm{F}}_{m}, \hat{\bm{\tau}}_{m}\end{bmatrix}^T$, $\hat{\bm{F}}_{m} \in \mathbb{R}^{3}$ denotes the estimated external force in translational space and $\hat{\bm{\tau}}_{m} \in \mathbb{R}^{3}$ represents estimated external torques in rotational space. However, in practical applications, the conventional momentum observer cannot reliably replace a force sensor due to the joint friction and unmodeled dynamics. The observer output in the real world is highly affected by the manipulator posture. To address this limitation, an NN is introduced to compensate for this gap. 

In this paper, force-related tasks are implemented in translational space so the proposed observer is designed for estimating the translational force. An NN $\bm{\Phi}(\bm{q}, \bm{\dot{q}})$ to compensate for force estimation is designed as
\begin{equation}
\bm{\hat{F}}_{\Phi(q, \dot{q})} = \bm{\hat{F}}_{m} + \bm{\Phi}(\bm{q}, \bm{\dot{q}}).
\label{eq:NN_F_ext_hat}
\end{equation}

In the training process, the input to the NN $\bm{\Phi}$ is $\bm{x} = [\bm{q},\bm{\dot{q}}]$, which is a 14-dimensional vector, while the network output is $\bm{y} = [\bm{F}_s - \bm{\hat{F}}_m]$, a 3-dimensional vector representing the force estimation error between real force $\bm{F}_s$ and the momentum observer force $\bm{\hat{F}}_m$. The NN consists of three fully connected layers with an architecture of $14 \rightarrow 64 \rightarrow 64 \rightarrow 3$. The rectified linear unit (ReLU) is adopted as the activation function for all hidden layers. The learning framework is implemented in Python using PyTorch.

\subsection{Learning-Based Adaptive Admittance Gains}
To adapt compliance during manipulation, a PPO policy is used to adjust the virtual stiffness. During the deployment, the trained policy generates a deterministic action $\bm{a}\in[-1,1]^3$. The action for each translational axis is mapped to a desired stiffness:
\begin{equation}
    K_{j}(t)
    =K_{\min,j}
    +\frac{a_{j}+1}{2}
    (K_{\max,j}-K_{\min,j}),
    \label{eq:map}
\end{equation}
where $j\in\{x,y,z\}$, and $0<K_{\min,j}<K_{\max,j}$ define the allowable stiffness range. In this paper, $K_{\min,j}=50$ and $K_{\max,j}=500$.

The virtual damping is adjusted together with the applied stiffness according to
\begin{equation}
    D_{j}(t)
    =2\sqrt{M_{j}K_{j}(t)},
    \label{eq:damp}
\end{equation}
where $M_{j}=0.2$ is the inertia along axis $j$. To limit the controller response, the implementation applies bounds on the compliant displacement, velocity, and stiffness commands. A force deadband is also applied to reduce sensitivity to small force estimation errors.

The admittance dynamics \eqref{eq:adm} are integrated numerically to obtain $\Delta\bm{x}$. The modified Cartesian trajectories in \eqref{eq:ref} are then sent to the low-level robot position controllers. In this architecture, PPO only adjusts the admittance parameters and does not directly command robot positions or joint torques.

\subsection{Policy Training and Reward Design}
The PPO policy is trained in MuJoCo using two simulated 7-DoF xArm7 manipulators performing cooperative object transportation. The policy observation is designed as a 140-dimensional vector which includes joint positions and velocities of both arms, desired and actual EE positions, EE tracking errors, current object states, target object states, current admittance, and interaction-force estimates. The three-dimensional action adjusts the Cartesian stiffness $\bm{K}(t)$ along the $x$, $y$, and $z$ axes.

The reward function is designed to balance the EE tracking accuracy, compliant interaction, and smooth stiffness adaptations. It is defined as
\begin{align}
r_t &= 1.5r_{\mathrm{tracking}}
    + r_{\mathrm{compliance}}
    - 0.1r_{\mathrm{smooth}},
    \label{eq:reward}\\
r_{\mathrm{tracking}}
&=\frac{1}{2}\sum_{i\in\{L,R\}}
\exp\left(-15\|\bm e_{\mathrm{EE},i}\|\right), \notag\\
r_{\mathrm{compliance}}
&=\frac{\Delta\bm x^\top\bm n_F}
{\Delta x_{\max}}, \notag\\
r_{\mathrm{smooth}}
&=\|\bm a_t-\bm a_{t-1}\|^2, \notag
\end{align}
where $\bm e_{\mathrm{EE},i}=\bm x_{i,cmd}-\bm x_i$ denotes the position-tracking error of Arm $i$. The vector $\bm n_F$ is the unit direction of the applied interaction force, and $\Delta x_{\max}$ is the maximum allowable compliant displacement magnitude.

The compliance reward measures the displacement along the applied force direction and rewards motion along the force direction. The smoothness term penalizes sudden changes in the stiffness output. The tracking reward uses an exponential function to encourage smaller EE position errors. These terms guide the policy to keep tracking performance and adapt robot compliance during physical interaction.

Randomized trajectories and disturbances are introduced in the training process to expose the policy to different manipulation conditions. The training configurations used in the PPO are summarized in Table~\ref{tab:train} with tuning during the simulation.

\begin{table}[ht]
\centering
\caption{PPO Training Configuration}
\label{tab:train}
\begin{tabular}{@{}ll@{}}
\hline
Setting & Value \\
\hline
Algorithm & PPO \\
Implementation & Stable-Baselines3 \\
Policy and value hidden layers & 256, 256 neurons each \\
Observation size & 140 \\
Action size & 3 \\
Training timesteps & $10^6$ \\
Parallel environments & 8 \\
Learning rate & $3\times10^{-4}$ \\
Rollout length & 1024 \\
Mini-batch size & 256 \\
Update epochs & 10 \\
Discount factor $\gamma$ & 0.99 \\
GAE parameter $\lambda$ & 0.95 \\
Entropy coefficient & 0.005 \\
Episode duration & 8 s \\
\hline
\end{tabular}
\end{table}

\section{Performance Evaluation}
\begin{figure*}[t]
    \centering
    \includegraphics[width=1\linewidth]{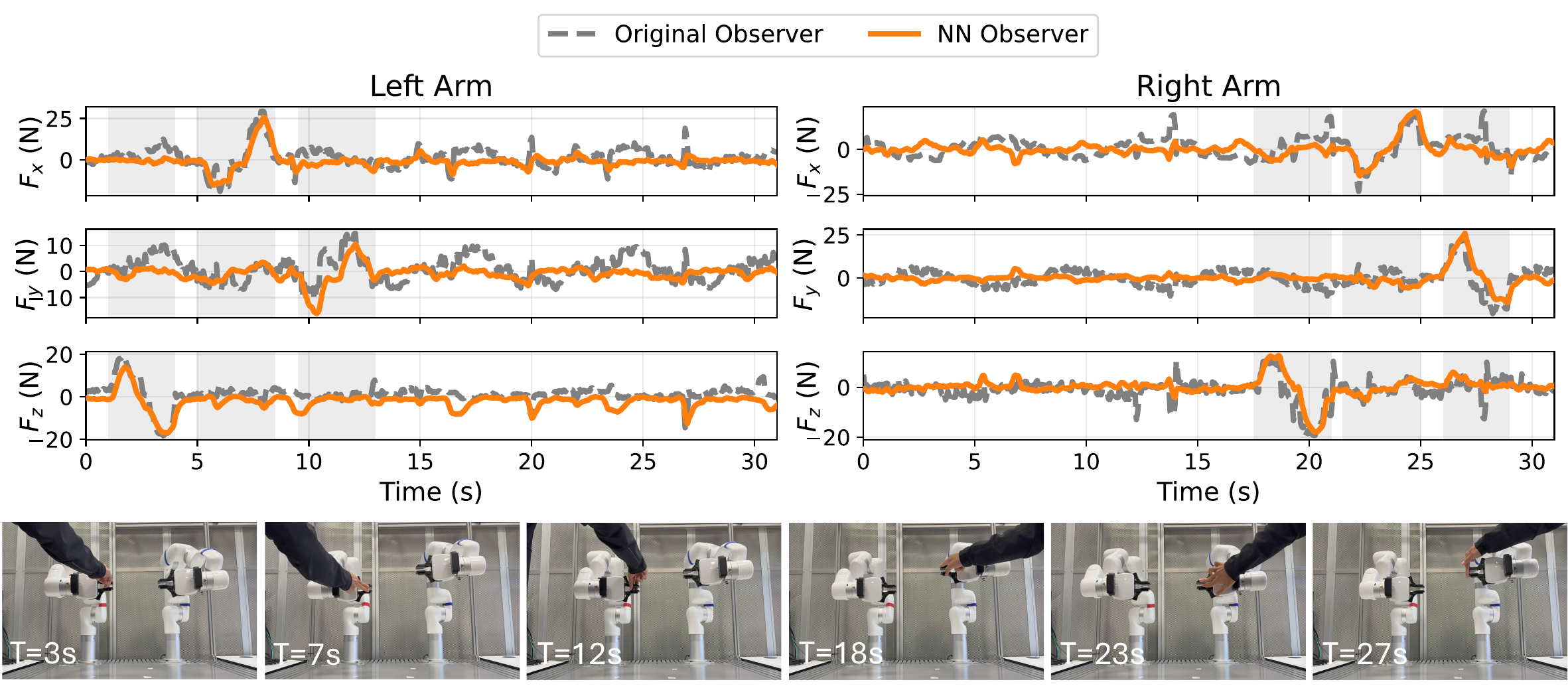}
    \caption{Force estimation traces for both arms: original momentum-observer output and NN-enhanced output along three Cartesian directions. Images below the curves illustrate representative human interactions when additional sudden forces are applied by the human hand at time $T=3, 7, 12$ seconds to the left manipulator and $T=18, 23, 27$ seconds to the right manipulator respectively. Shaded intervals indicate the illustrated force-interaction periods.}
    \label{fig:Observer}
\end{figure*}
\begin{figure*}[ht]
    \centering
    \subfloat[MuJoCo response.]{
        \includegraphics[width=0.5\linewidth]{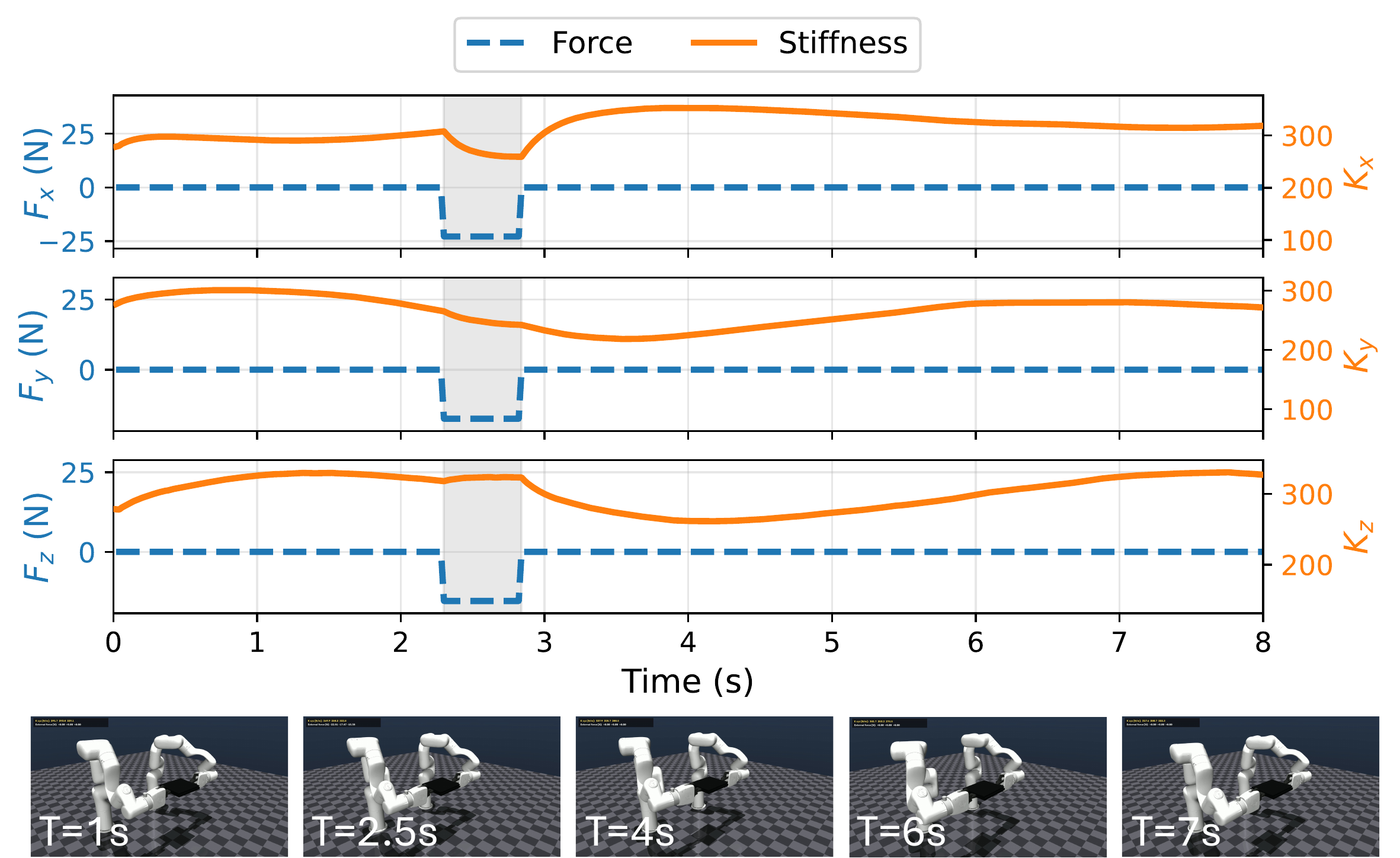}}
    \subfloat[Real dual-arm response.]{
        \includegraphics[width=0.5\linewidth]{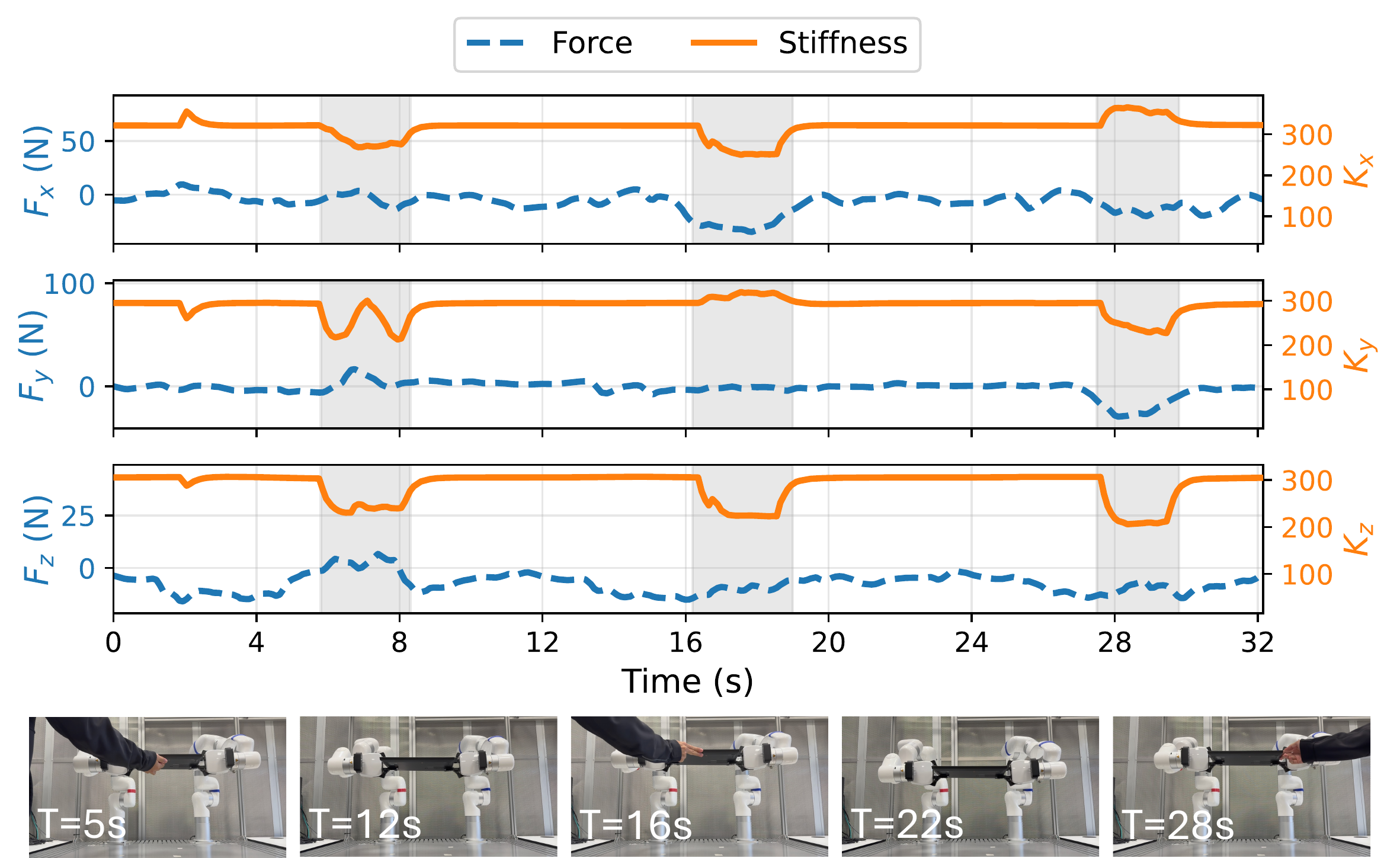}}
    \caption{Cartesian interaction forces (dashed blue) and PPO-scheduled stiffness (orange) in the x, y, and z directions.}
    \label{fig:Stiffness}
\end{figure*}
\begin{figure*}[ht]
    \centering
    \subfloat[Evaluation scenario 1.]{
        \includegraphics[width=0.5\linewidth]{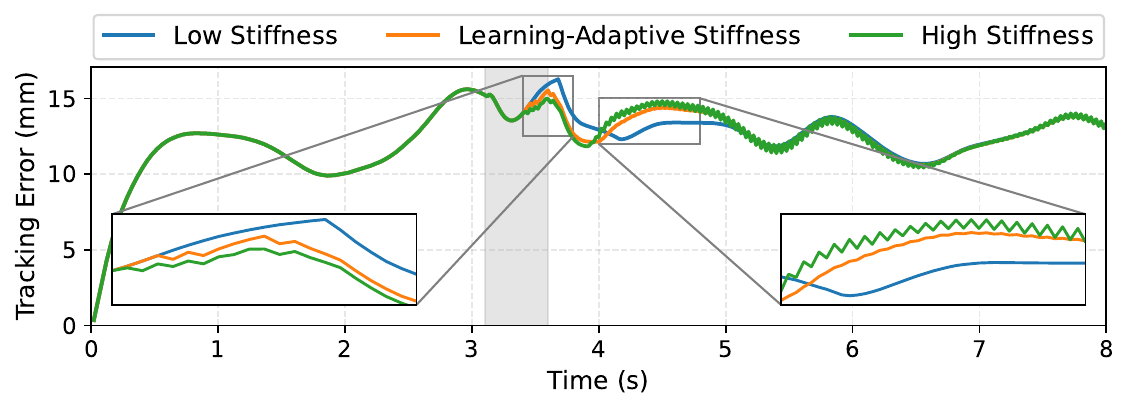}}
    \subfloat[Evaluation scenario 2.]{
        \includegraphics[width=0.5\linewidth]{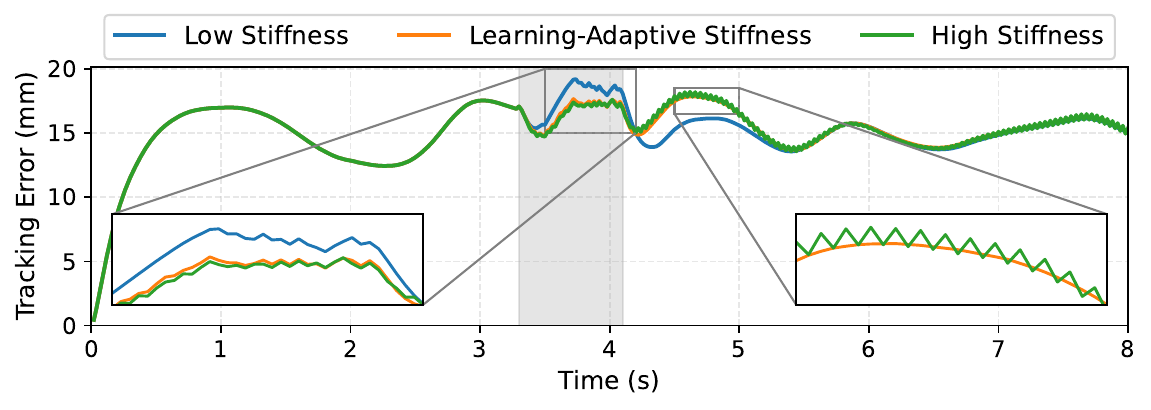}}
    \caption{Tracking-error comparisons for low constant, PPO-adaptive and high constant stiffness.}
    \label{fig:Error}
\end{figure*}
The hardware platform in Fig.~\ref{fig:Robot}(a) uses two UFactory xArm7 robots and a laptop as the transported object. Cartesian reference commands are transmitted at 100 Hz and the PPO policy runs at 50 Hz. An approximately 4s period at the start of trials is used for observer bias calibration. Motion and force limits, communication timeouts and missing update handling are incorporated in the deployment.

\subsection{Force Observer}
To evaluate the effectiveness of the proposed NN-enhanced force observer, physical interaction experiments were conducted on both arms. Two separate NNs were employed on two arms to enhance the force estimation performance. The training data were collected from eight distinct motion trajectories to capture diverse robot dynamics and improve the generalization capability of the networks. Fig. \ref{fig:Observer} compares the estimated external forces obtained from the conventional observer and the NN-enhanced observer along the three Cartesian directions. During no-contact periods, the actual external interaction force was assumed to be approximately zero. Therefore, the estimated external forces were expected to remain close to zero in the absence of external disturbances.

As shown in Fig. \ref{fig:Observer}, the original observer occasionally spikes because of the model error when no external force is applied. In contrast, the NN-enhanced observer produces smoother force estimates across all three force directions for both arms, with reduced fluctuations around the zero-force reference. Furthermore, when human forces are applied, the NN-enhanced observer preserves the smooth force responses and the correct directions.

These results demonstrate that the NN-enhanced observer effectively reduces noise in the estimated interaction forces. The improved force estimation provides a more reliable force feedback as a part of the PPO-based control policy observation. By reducing the influence of force noises, the proposed observer enables the PPO policy to adjust control parameters based on more consistent interaction information, potentially improving the stability and robustness of adaptive control during the interaction.

\subsection{Policy Performance}
To evaluate the effectiveness of the proposed PPO-based adaptive admittance control policy, experiments were conducted in MuJoCo simulations and on the physical robots. As shown in Fig. \ref{fig:Stiffness}(a), the PPO policy dynamically adjusts the interaction stiffness along the three directions based on external force feedback. Rather than following a predefined adjustment pattern, the policy adaptively changes stiffness according to the interaction conditions, balancing the compliance and tracking accuracy.

The proposed strategy was further validated through physical human-robot interaction experiments, as shown in Fig. \ref{fig:Stiffness}(b). The results demonstrate that the PPO policy successfully adapts the stiffness parameters in response to the human forces. Even though a lower stiffness can improve compliance during interaction, it may lead to larger tracking errors. Therefore, the learned policy dynamically regulates stiffness based on external forces while maintaining tracking performance.

Fig. \ref{fig:Error} compares the position tracking errors under fixed low stiffness, fixed high stiffness, and PPO-based adaptive stiffness control. In this paper, low stiffness was set to 50 and high stiffness was set to 500. Compared with the fixed low stiffness case, the proposed method reduces position tracking errors under external disturbances. Meanwhile, it mitigates the chattering observed under the case with a fixed high stiffness while achieving a comparable tracking accuracy.

Overall, these results demonstrate that the proposed method successfully balances the position tracking performance and interaction compliance performance. The force-dependent stiffness adaptation is validated in both simulation and real-world experiments. The methodologies in the paper can be extended to 6-DOF force/torque estimation within the same framework.


\section{Conclusions}
This paper presented a learning-enhanced sensorless adaptive admittance framework for cooperative dual-arm manipulation. A model-based momentum observer was augmented with an NN residual compensation. The NN provides smoother and more reliable Cartesian interaction force estimates without requiring force sensors. The estimated forces were incorporated into a Cartesian admittance controller, while a PPO policy dynamically adjusted the three translational stiffness parameters to balance position tracking accuracy and interaction compliance. The RL policy was trained in a dual-arm MuJoCo environment and successfully deployed on real-world dual-arm robots.

Experimental results demonstrated the effectiveness of the proposed framework in both simulation and real-world cases. The NN-enhanced observer reduced force estimation noise, while the PPO-based adaptive stiffness improved position tracking performance compared with fixed low stiffness and mitigated the oscillations associated with the case of fixed high stiffness. These results highlight the potential of learning-enhanced control for achieving robust and compliant physical interaction. Future work will focus on repeated human-guided transportation trials, object-level wrench estimation, more complicated tasks, and quantitative evaluation of sim-to-real robustness.

\bibliographystyle{IEEEtran}
\bibliography{Mybibfile}

@ARTICLE{Yu_2024_TIE,
  author={Yu, Xinbo and Liu, Sisi and Zhang, Shuang and He, Wei and Huang, Haifeng},
  journal={IEEE Transactions on Industrial Electronics}, 
  title={Adaptive Neural Network Force Tracking Control of Flexible Joint Robot With an Uncertain Environment}, 
  year={2024},
  volume={71},
  number={6},
  pages={5941-5949},
  doi={10.1109/TIE.2023.3290250}}

@ARTICLE{Cao_2023_TNNLS,
  author={Cao, Shengjie and Sun, Liang and Jiang, Jingjing and Zuo, Zongyu},
  journal={IEEE Transactions on Neural Networks and Learning Systems}, 
  title={Reinforcement Learning-Based Fixed-Time Trajectory Tracking Control for Uncertain Robotic Manipulators With Input Saturation}, 
  year={2023},
  volume={34},
  number={8},
  pages={4584-4595},
  doi={10.1109/TNNLS.2021.3116713}}

@ARTICLE{Chen_2024_TIE,
  author={Chen, Nuo and Wan, Lucas and Pan, Ya-Jun},
  journal={IEEE Transactions on Industrial Electronics}, 
  title={Robust and Adaptive Dexterous Manipulation With Vision-Based Learning From Multiple Demonstrations}, 
  year={2024},
  volume={},
  number={},
  pages={1-9},
  doi={10.1109/TIE.2024.3503610}}

@INPROCEEDINGS{Chen_2025_IECON,
  author={Chen, Nuo and Pan, Ya-Jun},
  booktitle={IECON 2025 - 51st Annual Conference of the IEEE Industrial Electronics Society}, 
  title={Model-Agnostic Meta-Learning Inspired Adaptive Control Framework for Unknown Payload Picking}, 
  year={2025},
  volume={},
  number={},
  pages={1-6},
}

@ARTICLE{Haddadin_2017_TRO,
  author={Haddadin, Sami and De Luca, Alessandro and Albu-Schaffer, Alin},
  journal={IEEE Transactions on Robotics}, 
  title={Robot Collisions: A Survey on Detection, Isolation, and Identification}, 
  year={2017},
  volume={33},
  number={6},
  pages={1292-1312},
}

@ARTICLE{Kommuri_2022_TMech,
  author={Kommuri, Suneel Kumar and Han, Seungyong and Lee, Sangmoon},
  journal={IEEE/ASME Transactions on Mechatronics}, 
  title={External Torque Estimation Using Higher Order Sliding-Mode Observer for Robot Manipulators}, 
  year={2022},
  volume={27},
  number={1},
  pages={513-523},
}

@inproceedings{Huo_2025_Actuators,
  title={Observer-Based Adaptive Robust Force Control of a Robotic Manipulator Integrated with External Force/Torque Sensor},
  author={Huo, Zixuan and Yuan, Mingxing and Zhang, Shuaikang and Zhang, Xuebo},
  booktitle={Actuators},
  volume={14},
  number={3},
  pages={116},
  year={2025},
  organization={MDPI}
}

@article{Al_2021_RCIM,
  title={Improving human robot collaboration through Force/Torque based learning for object manipulation},
  author={Al-Yacoub, Ali and Zhao, YC and Eaton, William and Goh, Yee Mey and Lohse, Niels},
  journal={Robotics and Computer-Integrated Manufacturing},
  volume={69},
  pages={102111},
  year={2021},
  publisher={Elsevier}
}

@article{Liu_2021_RCIM,
  title={Sensorless force estimation for industrial robots using disturbance observer and neural learning of friction approximation},
  author={Liu, Sichao and Wang, Lihui and Wang, Xi Vincent},
  journal={Robotics and Computer-Integrated Manufacturing},
  volume={71},
  pages={102168},
  year={2021},
  publisher={Elsevier}
}

@article{Cao_2021_RCIM,
  title={Contact force and torque sensing for serial manipulator based on an adaptive Kalman filter with variable time period},
  author={Cao, Feng and Docherty, Paul D and Ni, Siliang and Chen, XiaoQi},
  journal={Robotics and Computer-Integrated Manufacturing},
  volume={72},
  pages={102210},
  year={2021},
  publisher={Elsevier}
}

@ARTICLE{Park_2022_TMECH,
  author={Park, Kyu Min and Park, Younghyo and Yoon, Sangwoong and Park, Frank C.},
  journal={IEEE/ASME Transactions on Mechatronics}, 
  title={Collision Detection for Robot Manipulators Using Unsupervised Anomaly Detection Algorithms}, 
  year={2022},
  volume={27},
  number={5},
  pages={2841-2851},
}

@article{Anand_2024_ACCESS,
  author  = {Akhil S. Anand and Rituraj Kaushik and Jan Tommy Gravdahl and Fares J. Abu-Dakka},
  title   = {Data-Efficient Reinforcement Learning for Variable Impedance Control},
  journal = {IEEE Access},
  year    = {2024},
  volume  = {12},
  pages   = {15631--15641},
  doi     = {10.1109/ACCESS.2024.3355311}
}

@article{Zhang_2024_RAL,
  author  = {Heng Zhang and Gokhan Solak and Gustavo J. G. Lahr and Arash Ajoudani},
  title   = {{SRL-VIC}: A Variable Stiffness-Based Safe Reinforcement Learning for Contact-Rich Robotic Tasks},
  journal = {IEEE Robotics and Automation Letters},
  year    = {2024},
  volume  = {9},
  number  = {6},
  pages   = {5631--5638},
  doi     = {10.1109/LRA.2024.3396368}
}

@article{Jin_2025_TMECH,
  author  = {Zhehao Jin and Andong Liu and Wen-an Zhang and Li Yu and Chenguang Yang},
  title   = {Learning Stable State-Dependent Variable Impedance Control for Compliant Manipulation},
  journal = {IEEE/ASME Transactions on Mechatronics},
  year    = {2025},
  volume  = {30},
  number  = {5},
  pages   = {3362--3373},
  doi     = {10.1109/TMECH.2024.3466950}
}

@article{Su_2026_RCIM,
  author  = {Jianhua Su and Jinpo Zheng and Liancheng Shen},
  title   = {Robot Assembly Using Variable Admittance Control with Reinforcement Learning from Demonstrations in a Constrained Region},
  journal = {Robotics and Computer-Integrated Manufacturing},
  year    = {2026},
  volume  = {100},
  pages   = {103259},
  doi     = {10.1016/j.rcim.2026.103259}
}

@inproceedings{Nini_2025_IROS,
  author    = {Matteo Nini and Andrea Pupa and Cristian Secchi and Cesare Fantuzzi and Federica Ferraguti},
  title     = {The Art of Not Getting Smacked: {ISO/TS} 15066-Compliant Variable Admittance Control for Safe Human-Robot Interaction},
  booktitle = {2025 IEEE/RSJ International Conference on Intelligent Robots and Systems (IROS)},
  year      = {2025},
  doi       = {10.1109/IROS60139.2025.11247254}
}

@inproceedings{Karim_2025_ICRA,
  author    = {Md Faizal Karim and Shreya Bollimuntha and Mohammed Saad Hashmi and Autrio Das and Gaurav Singh and Srinath Sridhar and Arun Kumar Singh and Nagamanikandan Govindan and K. Madhava Krishna},
  title     = {{DA-VIL}: Adaptive Dual-Arm Manipulation with Reinforcement Learning and Variable Impedance Control},
  booktitle = {2025 IEEE International Conference on Robotics and Automation (ICRA)},
  year      = {2025},
  pages     = {11896--11903},
  doi       = {10.1109/ICRA55743.2025.11127487}
}

@inproceedings{Mahfouz_2026_ICRA,
  author    = {Dalia M. Mahfouz and Paolo Di Lillo and Omar M. Shehata and Elsayed Morgan and Filippo Arrichiello},
  title     = {Adaptive Physical Human--Robot Interaction via a Passivity-Aware Model Predictive Variable Admittance Control},
  booktitle = {2026 IEEE International Conference on Robotics and Automation (ICRA)},
  year      = {2026},
  doi       = {10.1109/ICRA57385.2026.11695860}
}

@inproceedings{Bronars_2026_RSS,
  author    = {Antonia Bronars and Younghyo Park and Pulkit Agrawal},
  title     = {Tune to Learn: How Controller Gains Shape Robot Policy Learning},
  booktitle = {Proceedings of Robotics: Science and Systems (RSS)},
  year      = {2026},
  address   = {Sydney, Australia},
  doi       = {10.15607/RSS.2026.XXII.139}
}

@article{Szewczyk_2002_JRS,
  title={Planning and controlling cooperating robots through distributed impedance},
  author={Szewczyk, J{\'e}r{\^o}me and Plumet, Fr{\'e}d{\'e}ric and Bidaud, Philippe},
  journal={Journal of Robotic Systems},
  volume={19},
  number={6},
  pages={283--297},
  year={2002},
  publisher={Wiley Online Library}
}

@article{Lee_2013_TIE,
  title={Relative impedance control for dual-arm robots performing asymmetric bimanual tasks},
  author={Lee, Jinoh and Chang, Pyung Hun and Jamisola, Rodrigo S},
  journal={IEEE transactions on industrial electronics},
  volume={61},
  number={7},
  pages={3786--3796},
  year={2013},
  publisher={IEEE}
}
\end{document}